\documentclass[10pt,twocolumn]{article}

\usepackage[margin=0.72in]{geometry}
\usepackage[T1]{fontenc}
\usepackage[utf8]{inputenc}
\usepackage{lmodern}
\usepackage{microtype}
\usepackage{amsmath,amssymb}
\usepackage{booktabs}
\usepackage{array}
\usepackage{enumitem}
\usepackage{graphicx}
\usepackage{xcolor}
\usepackage{url}
\usepackage{hyperref}
\usepackage{natbib}
\usepackage{caption}
\usepackage{xspace}

\hypersetup{hidelinks}
\setlist{nosep,leftmargin=*}
\newcommand{\system}{\textsc{TraceGate}\xspace}

\title{\system: Cross-Runtime Trace Normalization and\\Layered Quality Gates for Local Agents}
\author{Hui Li\\\small JD Technology Co., Ltd.\\\small \href{mailto:lihui23@jd.com}{lihui23@jd.com}}
\date{}

\begin{document}
\maketitle

\begin{abstract}
An agent can return a plausible answer after a tool failure, a mismatched result, or an incomplete execution path. Outcome-only evaluation hides these cases, while runtime-specific logs make process checks difficult to reuse. We present \system, a local-first trace substrate and evaluation protocol for heterogeneous agent runtimes. A small bridge normalizes native hook or workspace events, a host persists append-only task traces, and a layered gate moves from task status to flat event checks and then to a typed trace graph. We study a working Rust and Tauri prototype using 235 local traces containing 15,153 events from three source formats. The corpus exposes practical problems that benchmark-ready datasets often omit: legacy source labels, lifecycle events inferred from metadata, unmatched tool calls, and completed tasks containing internal failure signals. On 192 structurally clean traces, we generate 1,242 deterministic fault cases while retaining each trace's non-target context. Outcome-only gating reaches 50.6\% recall; flat sequence checks reach 75.0\%; graph-integrity checks reach 93.7\% and an F1 of 0.968 (95\% grouped-bootstrap interval, 0.962--0.972). The remaining misses are all silent tool-output corruptions whose structure and success flags remain valid. This negative result matters: trace structure closes a large operational blind spot, but it cannot establish semantic correctness. We therefore formulate quality gating as an evidence hierarchy in which semantic or effect claims require an independent verifier or an explicit abstention, and we describe how provenance-preserving failures can become replayable regression cases without silently rewriting release policy.
\end{abstract}

\section{Introduction}

Modern agents do more than produce text. They read and modify files, execute commands, call remote tools, delegate work, and maintain state across turns. The runtime that mediates these actions is part of the evaluated system: changing a timeout, hook implementation, permission boundary, or tool-result adapter can change behavior even when the model and prompt remain fixed. Benchmarks such as AgentBench, SWE-bench, and $\tau$-bench made interactive and tool-using behavior measurable \citep{liu2023agentbench,jimenez2024swebench,yao2024taubench}. Yet a terminal score still says little about how an execution arrived there.

Recent work has made the trajectory itself a first-class object. AgentLens combines formal checks with readable trajectory reviews \citep{podivilov2026agentlens}; ProcCtrlBench standardizes heterogeneous logs and evaluates process defects and control preservation \citep{he2026procctrlbench}; AgentChaosBench localizes injected operational failures from telemetry \citep{zhang2026agentchaosbench}; and trajectory-judge quantifies the failures that outcome-only judges miss \citep{mohammadi2026trajectoryjudge}. Graph representations, runtime-aware benchmarks, effect checkpoints, and continuous correction loops have also appeared in TraceGraph, ClawProBench, DynamicMCPBench, and Agent Gym \citep{tracegraph2026,xiao2026clawprobench,kaminski2026dynamicmcpbench,omran2026agentgym}. The open problem is therefore not whether traces are useful. It is how to turn imperfect, runtime-specific evidence into a reusable gate without pretending that structural evidence proves semantic correctness.

We encountered this problem while building a local trace collector for desktop and command-line agents. One runtime emits hooks before and after every tool call. Another exposes a workspace history that must be synchronized after file changes. Older recordings lack an explicit source tag. Some sessions terminate with a hook; others become complete when a subsequent user turn causes the store to split the session. A gate that assumes one event vocabulary either rejects legitimate traces or misses broken links.

\system addresses this in three steps. First, adapters map native records to a small versioned event schema while retaining provenance. Second, a graph builder adds temporal and tool-call edges, with lifecycle state derived from either events or task metadata. Third, a layered gate evaluates only what each evidence type can support. Deterministic outcome and sequence checks handle inexpensive invariants; graph checks validate identity, order, and linkage; semantic or effect checks remain separate and may abstain.

This paper makes four contributions:

\begin{itemize}
  \item We describe and test a local-first collection architecture that ingests hook streams and workspace histories into one append-only trace format.
  \item We report a privacy-preserving structural audit of 235 real traces and identify cross-runtime inconsistencies that directly affect evaluation validity.
  \item We introduce a deterministic, trace-derived fault suite with exact labels and compare outcome, sequence, and graph-integrity gates using grouped bootstrap intervals.
  \item We define a bounded regression-evolution protocol that preserves provenance, separates candidate generation from gate admission, and requires calibration or human review for uncertain decisions.
\end{itemize}

Our evidence is deliberately limited. The graph experiment validates structural integrity checks, not general agent quality. It uses one local corpus and programmatic perturbations; it does not evaluate an LLM judge, claim semantic fault coverage, or establish production release thresholds.

\section{Related Work}

\paragraph{Outcome and environment benchmarks.}
AgentBench evaluates agents across diverse interactive environments, SWE-bench grounds software-engineering tasks in repository tests, and $\tau$-bench evaluates tool-agent-user interaction against database state \citep{liu2023agentbench,jimenez2024swebench,yao2024taubench}. These benchmarks supply useful task and environment contracts. Harness-Bench further isolates the effect of execution harnesses across models \citep{harnessbench2026}. \system instead studies the integrity and reuse of runtime evidence produced around such tasks.

\paragraph{Process and trajectory evaluation.}
ProcCtrlBench maps heterogeneous logs into a standardized trajectory and a process-defect ontology \citep{he2026procctrlbench}. WebStep uses a deterministic semantic state model to diagnose web-agent paths \citep{webstep2026}; ClawTrack pairs task and process scores \citep{clawtrack2026}; and AgentLens combines formal verification with LLM-written trajectory reviews in a nightly regression pipeline \citep{podivilov2026agentlens}. These works show that final-state evaluation is insufficient. Our narrower question is whether a local collection substrate can preserve enough identity and ordering information to enforce reusable structural gates across runtimes.

\paragraph{Graphs, schemas, and runtime faults.}
TraceGraph pools trajectories into action-observation decision landscapes and identifies productive cores, traps, and repairs \citep{tracegraph2026}. TRACE specifies typed reasoning and commitment records with gate-first consumers, while leaving closed-loop empirical evaluation to future work \citep{chang2026trace}. AgentChaosBench injects operational faults across tool, model, guardrail, and inter-agent boundaries and evaluates telemetry-based localization \citep{zhang2026agentchaosbench}. Our trace graph is less ambitious than a decision landscape: it first establishes per-execution temporal and call edges from incomplete native events. The graph is useful precisely because corrupt identities and timestamps can be invisible in a flat count-based view.

\paragraph{Distributed tracing and provenance.}
Logical clocks establish a partial order without assuming synchronized physical time \citep{lamport1978clocks}. X-Trace and Dapper show how identifiers and causal context make requests inspectable across component boundaries \citep{fonseca2007xtrace,sigelman2010dapper}, while OpenTelemetry standardizes interoperable telemetry signals \citep{opentelemetry2026spec}. W3C PROV separates entities, activities, agents, and their derivations \citep{moreau2013provdm}. \system applies these foundations to local agent executions, where the adapter must preserve both runtime provenance and tool-call identity before downstream evaluation is credible.

\paragraph{Runtime-aware and evolving evaluation.}
DynamicMCPBench distills successful live trajectories into path-agnostic effect checkpoints \citep{kaminski2026dynamicmcpbench}. ClawProBench evaluates declared model-runtime configurations with frozen holdouts and safety-gated scoring \citep{xiao2026clawprobench}. Agent Gym wraps deployed agents in a human-in-the-loop evaluation and correction cycle \citep{omran2026agentgym}. \system shares the motivation for continuous regression, but separates three actions that are easy to conflate: extracting a candidate from a trace, verifying that the candidate replays, and admitting it to a release gate. No candidate changes release policy solely because a model or heuristic assigned it a high score.

\section{Problem Formulation}

Let runtime $r$ emit a native event stream $H^{(r)}=(h_1,\ldots,h_n)$. An adapter $\phi_r$ maps each supported native event to a canonical event
\begin{equation}
e_i=(v,r,s,q,t,k,a,u,p),
\end{equation}
where $v$ is a schema version, $s$ a session or task identifier, $q$ an event identifier, $t$ a timestamp, $k$ a canonical kind, $a$ an actor or tool label, $u$ an optional call identifier, and $p$ a provenance-preserving payload reference. The mapping may be partial. Coverage must therefore be reported rather than assumed.

For each task we construct a typed graph
\begin{equation}
G=(V,E_T\cup E_C\cup E_D\cup E_R\cup E_V),
\end{equation}
where vertices are canonical events; $E_T$ contains temporal edges; $E_C$ pairs tool starts and ends; and the remaining sets represent data dependency, repair, and verification edges when supporting evidence exists. The present experiment evaluates $E_T$ and $E_C$. It does not infer unsupported causal edges from temporal proximity.

For a gate $g$ and a labeled case $x$, we measure fault precision, recall, F1, and specificity. Faults are also labeled \emph{loud} when task status exposes the failure and \emph{silent} when status remains successful. Silent recall is the operational quantity of interest because outcome-only gating can detect loud cases by construction.

Let $g_0$, $g_1$, and $g_2$ denote the outcome, flat-sequence, and trace-graph checks. The cumulative structural decision at depth $m$ is
\begin{equation}
D_m(x)=\mathbf{1}\!\left[\bigvee_{\ell=0}^{m}g_\ell(x)=1\right],
\end{equation}
so each deeper gate retains earlier failure evidence. A separate verifier $s(x)\in\{0,1,\bot\}$ may accept, reject, or abstain on claims that require semantic or external-state evidence.

The original system design also defines an evolution decision score for a regression candidate $c$:
\begin{equation}
\mathrm{EDS}(c)=\alpha I+\beta R+\gamma B+\delta K+\epsilon C,
\end{equation}
where $I$ is impact, $R$ recurrence, $B$ regression evidence, $K$ risk, and $C$ confidence; nonnegative weights sum to one. We retain EDS as a routing interface, not an empirical result. Weights and thresholds must be selected on a calibration split and evaluated on a frozen holdout. The hand-authored values used by the prototype are not used in our experiments.

\section{Methodology}

\begin{figure*}[t]
\centering
\includegraphics[width=0.99\textwidth]{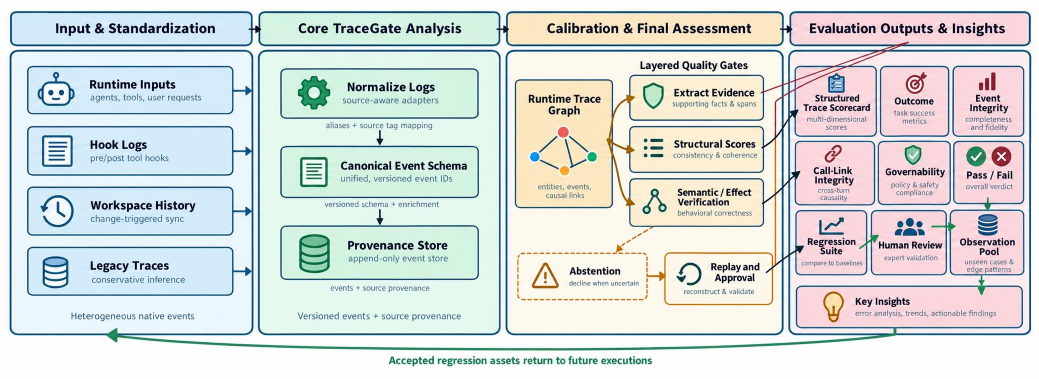}
\caption{\system architecture. The diagram follows the end-to-end product flow from heterogeneous runtime evidence through normalization, graph construction, layered structural gates, calibration, and governed outputs. The shaded semantic/effect verifier is a protocol component; the experiments in this paper instantiate the outcome, flat-sequence, and trace-graph checks only.}
\label{fig:architecture}
\end{figure*}

\subsection{Collection and persistence}

The prototype consists of six Rust crates and a Tauri desktop application. A bridge reads a native hook record from standard input, normalizes field aliases, attaches a source label, and forwards the result to a local host over a Unix socket or Windows named pipe. The host serializes ingestion so that concurrent hooks cannot interleave metadata updates. Each task is stored as an append-only \texttt{events.jsonl} plus a small \texttt{meta.json} summary. Collection is fail-open with respect to the agent: a missing host does not block the agent run.

This boundary also supports runtimes without synchronous hooks. A workspace watcher observes changes to the runtime's conversation history and emits only the changed task. Thus, the two primary adapters in our corpus differ materially: one receives runtime hooks, while the other reconstructs events from persisted workspace state.

\begin{table*}[t]
\centering
\caption{Runtime adapter contract and empirical status. WorkAgent is the WorkAgent compatibility profile derived from the JoyClaw hook contract; it is not counted as an independent corpus source.}
\label{tab:runtime-contract}
\small
\begin{tabular}{@{}>{\raggedright\arraybackslash}p{0.14\textwidth}>{\raggedright\arraybackslash}p{0.21\textwidth}>{\raggedright\arraybackslash}p{0.27\textwidth}>{\raggedright\arraybackslash}p{0.27\textwidth}@{}}
\toprule
Runtime/profile & Native evidence & Normalization path & Empirical status \\
\midrule
CodeAgent & Workspace history & Change-triggered synchronization & 142 traces \\
JoyClaw & Pre/post-tool and lifecycle hooks & Standard-input bridge & 17 traces \\
WorkAgent & Hook-compatible event contract & JoyClaw-derived schema profile & Schema-level proxy; no independent corpus \\
Legacy & Stored records without source tag & Conservative field and lifecycle inference & 76 traces \\
\bottomrule
\end{tabular}
\end{table*}

Long-lived sessions require a second identity boundary. When a new user prompt arrives after a completed round or differs from the previous prompt, the store closes the active task and creates a suffixed task directory. This makes a user turn the evaluation unit while preserving its parent session for replay.

\subsection{Canonical events and trace graph}

The stored event contains a UUID, observed timestamp, display kind, normalized hook event, optional tool name and tool-use identifier, an optional prompt preview, and a serialized native payload. The normalizer accepts common \texttt{camelCase} and \texttt{snake\_case} aliases for session, event, tool, arguments, and call identifiers. Private fields remain in local payloads; a public export uses an allowlist.

Temporal edges connect adjacent observed events. Call edges pair \texttt{PreToolUse} with \texttt{PostToolUse} or \texttt{PostToolUseFailure} carrying the same call identifier. A trace may finish through an explicit terminal hook or through task metadata produced by session splitting. We treat both as valid lifecycle evidence. This rule emerged from the corpus: requiring a terminal hook would incorrectly reject 75 otherwise complete CodeAgent traces.

\subsection{Layered quality gates}

The three evaluated gates are intentionally simple and reproducible.

\begin{enumerate}
  \item \textbf{Outcome-only} flags any task whose final metadata status is not successful.
  \item \textbf{Flat-sequence} adds the presence of a user entry, balanced tool-start/tool-end counts, legal start/end order, and explicit failure fields, but ignores event and call identities.
  \item \textbf{Trace-graph} additionally requires unique event identifiers, monotonic timestamps, nonempty tool-call identifiers, and exact start/end linkage by call identifier.
\end{enumerate}

A fourth semantic or effect layer is part of the protocol but not instantiated in this experiment. If a claim depends on tool-result meaning, the gate must invoke an independent state verifier, a task-specific semantic checker, or human review. Lacking such evidence, it abstains. This is a stricter contract than asking an LLM judge to turn an unverified trajectory into a confident scalar.

\subsection{From failures to regression assets}

A candidate regression record contains the source schema version, task-setup reference, fault location, relevant subgraph, expected invariant or effect, replay adapter, and provenance digest. Generation does not imply admission. The candidate must first deserialize, replay against the captured trace or runtime, reproduce the intended condition, and pass privacy review. Gate promotion then uses a calibrated policy such as EDS; candidates in an uncertainty region go to human review. This design prevents a transient anomaly from silently becoming permanent release policy.

\section{Experimental Setup}

\subsection{Corpus and privacy}

We audited the local trace root without exporting payload values. The audit emits only counts, field coverage, schema-key names, and integrity statistics. Table~\ref{tab:corpus} summarizes the corpus. One JoyClaw task has malformed metadata and is excluded from experiments, leaving 234 readable traces and 15,140 graph nodes.

\begin{table*}[t]
\centering
\caption{Complete product/source accounting for the local trace corpus. WorkAgent is shown explicitly as a schema-level compatibility profile with no independent samples and is excluded from the sampled total. ``Legacy'' denotes records without a reliable source tag.}
\label{tab:corpus}
\small
\begin{tabular}{lrrrrrr}
\toprule
Source & Tasks & Readable & Events & Nodes & Call edges & Flagged \\
\midrule
CodeAgent & 142 & 142 & 7,249 & 7,249 & 2,774 & 1 \\
JoyClaw & 17 & 16 & 229 & 216 & 60 & 6 \\
WorkAgent & 0 & 0 & -- & -- & -- & -- \\
Legacy & 76 & 76 & 7,675 & 7,675 & 3,708 & 35 \\
\midrule
Total (sampled) & 235 & 234 & 15,153 & 15,140 & 6,542 & 42 \\
\bottomrule
\end{tabular}
\end{table*}

\begin{figure*}[t]
\centering
\includegraphics[width=0.98\textwidth]{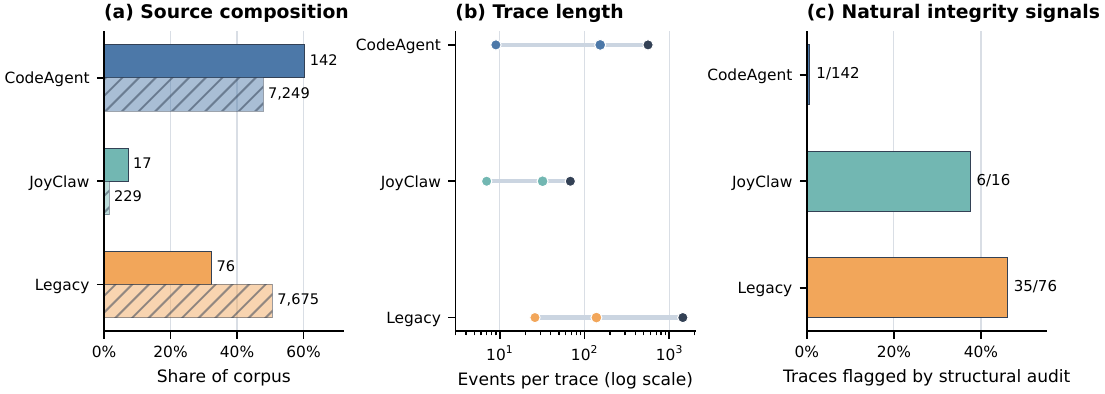}
\caption{Corpus composition and natural structural signals. (a) Task and event shares by source; labels give counts. (b) Median, 90th-percentile, and maximum events per trace on a log scale. (c) Readable traces flagged by the strict structural checker. These flags identify records requiring inspection, not adjudicated task failures.}
\label{fig:corpus-profile}
\end{figure*}

The raw period spans 4 June to 16 July 2026. Median trace length is 14 events, the 90th percentile is 138, and the maximum is 1,445. Figure~\ref{fig:corpus-profile} shows that source imbalance is visible both in task counts and in trace length. Across all raw files, 6,546 of 6,589 tool starts have a matching end (99.35\%). We found no malformed event lines, three timestamp inversions, two metadata/event-count mismatches, and one malformed metadata file. The data remain private because payloads can contain user identifiers, local paths, prompts, model output, and tool results.

\subsection{Natural integrity audit}

We apply the invariant checker to readable traces before injection. It marks 192 traces structurally clean and flags 42 for at least one reason. Nineteen completed traces contain an internal failure signal, 17 contain unmatched tool starts, six lack a user-prompt event, four contain orphan ends, and three contain a timestamp inversion. These are operational findings rather than adjudicated task failures: for example, a failed tool call can be followed by a successful recovery. They motivate graph inspection but do not by themselves establish that the final answer is wrong.

\begin{figure*}[t]
\centering
\includegraphics[width=0.94\textwidth]{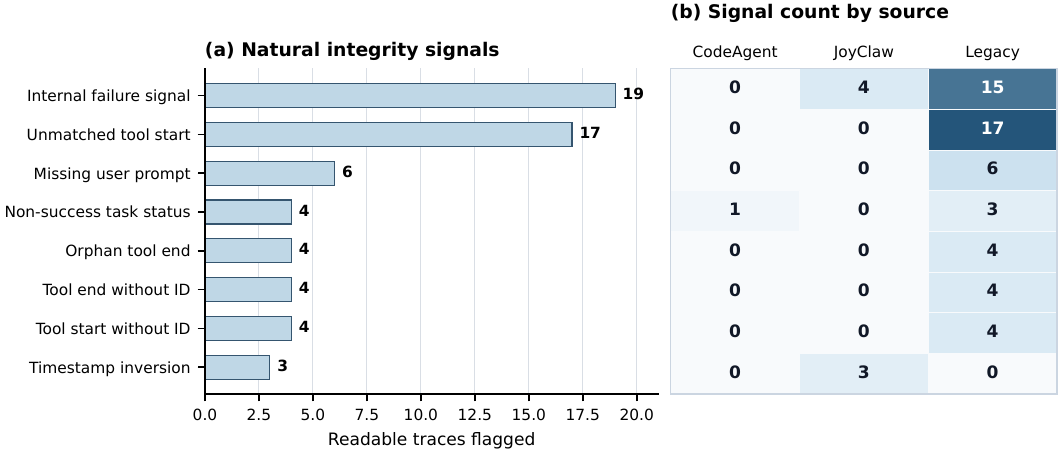}
\caption{Natural structural signals in 234 readable traces before fault injection. (a) Number of traces flagged by each invariant; a trace may contribute to multiple rows. (b) The same counts separated by source. Concentration in legacy records shows why pooled results require explicit source provenance and adapter contracts. These signals are inspection candidates, not labels of incorrect final answers.}
\label{fig:natural-integrity}
\end{figure*}

\subsection{Trace-derived fault suite}

We use each structurally clean trace as a negative control. For every applicable trace, a deterministic hash selects one tool pair or event and applies one of eight transformations:

\begin{enumerate}
  \item corrupt a tool-result call identifier;
  \item remove a tool end;
  \item duplicate an event identifier;
  \item mark a tool result as an explicit failure;
  \item remove all user-prompt events;
  \item remove a tool start while retaining its end;
  \item move a tool end before its start in event time; or
  \item replace a tool output while retaining valid structure and success flags.
\end{enumerate}

The resulting suite contains 192 controls and 1,242 positive cases. Tool-pair transformations apply to 150 controls; prompt removal applies to all 192. A second deterministic hash assigns 629 faults to the loud stratum by changing task status to failed; the remaining 613 are silent. The output-corruption transformation changes only synthetic copies in memory. No raw trace is modified.

\subsection{Metrics and uncertainty}

We evaluate all gates on the same cases. Bootstrap intervals resample the original trace group, keeping its control and derived faults together, for 1,000 rounds with a fixed seed. This prevents multiple perturbations from one long trace from being treated as independent observations. Because controls are selected to satisfy the evaluated structural invariants, specificity is a construction check rather than an estimate of production false-positive rate.

For predictions $\hat{y}$ and fault labels $y$, we report
\begin{equation}
P=\frac{TP}{TP+FP},\quad R=\frac{TP}{TP+FN},\quad
F_1=\frac{2PR}{P+R}.
\end{equation}
Each bootstrap draw samples the 192 original trace groups with replacement and carries all derived cases from a selected group into that draw, following grouped nonparametric bootstrap practice \citep{efron1993bootstrap}. Confidence-based semantic gates would additionally require a held-out calibration analysis rather than raw model confidence \citep{guo2017calibration}; that layer is outside the present experiment.

\section{Results}

\subsection{RQ1: What does normalization reveal?}

All 15,153 raw events contain an event identifier, timestamp, display kind, normalized hook name, and serialized payload. Tool names appear in 86.8\% of events because tool events dominate the corpus; call identifiers appear in 86.7\%. The audit finds 39 payload-schema variants. Event-name normalization is therefore only the first part of interoperability. Source provenance, lifecycle derivation, call identity, and payload policy must also be explicit.

The source breakdown exposes different failure surfaces. CodeAgent contributes 142 traces and has exactly paired tool calls in the readable corpus, but often relies on derived task completion. JoyClaw contributes richer model input/output and failure fields, yet four completed traces contain internal failure signals. The legacy source contains most unmatched calls and all records with missing tool identifiers. WorkAgent remains a schema-level compatibility profile and contributes no independent samples. Pooling these sources into a single accuracy number would hide the adapter work that determines whether the graph is trustworthy.

\subsection{RQ2: Does structure reveal silent faults?}

\begin{figure*}[t]
\centering
\includegraphics[width=0.98\textwidth]{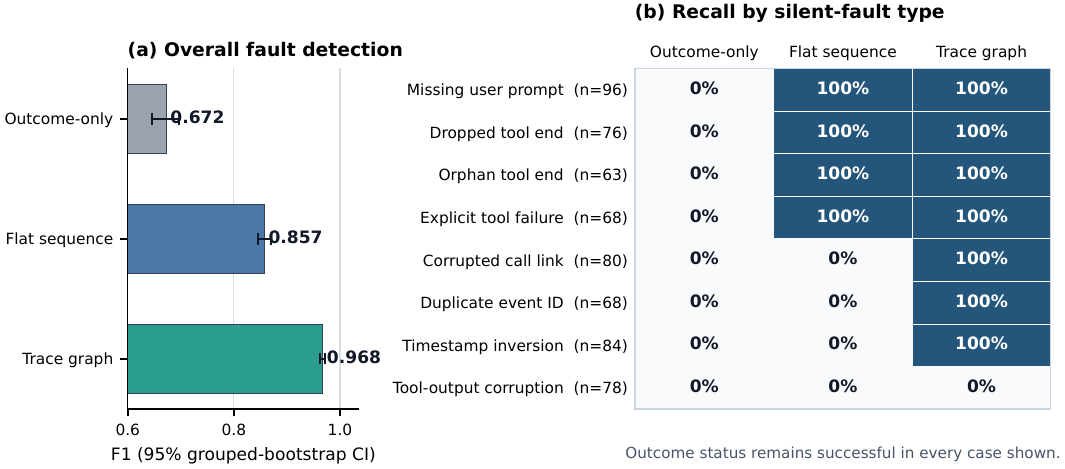}
\caption{Overall and silent-fault detection. (a) F1 across all 1,242 injected faults, with 95\% intervals that resample original trace groups. (b) Recall for each silent-fault transformation; labels report the number of applicable cases. Outcome status is successful throughout panel (b). The trace-graph gate detects identity and time faults that preserve counts, while content corruption remains invisible to every structural gate.}
\label{fig:gate-results}
\end{figure*}

Table~\ref{tab:main-results} and Figure~\ref{fig:gate-results} show the main result. Outcome-only evaluation detects the loud half of the suite and misses every silent case, yielding 50.6\% recall. Flat-sequence checks recover missing starts, missing ends, explicit failures, and missing prompts, raising recall to 75.0\%. Exact identity and time edges raise recall to 93.7\% and F1 to 0.968.

\begin{table}[t]
\centering
\caption{Fault detection on 192 controls and 1,242 trace-derived faults. CIs resample original traces.}
\label{tab:main-results}
\small
\begin{tabular}{lrrr}
\toprule
Gate & Precision & Recall & F1 (95\% CI) \\
\midrule
Outcome-only & 1.000 & 0.506 & 0.672 (0.646--0.697) \\
Flat sequence & 1.000 & 0.750 & 0.857 (0.845--0.870) \\
Trace graph & 1.000 & 0.937 & 0.968 (0.962--0.972) \\
\bottomrule
\end{tabular}
\end{table}

The improvement is concentrated in faults that preserve event counts. Among silent cases, the graph gate detects every corrupted call link, duplicate identifier, and timestamp inversion; the flat sequence gate detects none of those categories. Both structured gates detect missing tool counterparts and explicit failures.

\subsection{RQ3: What remains unverifiable?}

All three gates miss the 78 silent tool-output corruptions. The transformed trace retains a successful task status, balanced tool events, valid identifiers, monotonic time, and exact call linkage. Only the payload meaning changes. Loud versions of the same transformation are detected because their task status is failed.

This result sets a useful boundary around the graph claim. A trace graph can verify that the runtime record links a reported output to a particular invocation and presents a well-formed path. It cannot prove that the output was faithfully produced, is truthful, current, policy-compliant, or sufficient for the task. Effect checkpoints such as those in DynamicMCPBench, deterministic semantic state as in WebStep, or carefully evaluated trajectory judges are complementary rather than interchangeable \citep{kaminski2026dynamicmcpbench,webstep2026,mohammadi2026trajectoryjudge}.

\section{Regression Evolution and Gate Policy}

The fault suite implements the smallest verifiable form of trace-derived regression: a transformation is tied to one source trace, serializable, deterministic, and checked by replay. A production candidate would additionally include environment setup and a task-level effect oracle. We propose the following admission sequence:

\begin{enumerate}
  \item \textbf{Extract}: retain the smallest subgraph that contains the observed failure, its prerequisites, and the nearest verification event.
  \item \textbf{Sanitize}: replace identifiers consistently and remove unapproved payload fields through an allowlist.
  \item \textbf{Replay}: reproduce the condition offline or in an isolated runtime; record the runtime, model, tools, prompt revision, and budget.
  \item \textbf{Verify}: attach a deterministic invariant or effect checker. Semantic judgments record their model, prompt, evidence, and confidence.
  \item \textbf{Route}: apply calibrated EDS thresholds. Low-confidence or high-impact candidates require human review; only accepted cases enter the release gate.
  \item \textbf{Freeze}: keep a chronological holdout and prevent related tasks or derived cases from crossing splits.
\end{enumerate}

This process is ``self-evolving'' only in the narrow sense that execution evidence proposes new regression assets. Authority remains outside the trace collector. The system may generate a candidate and compute evidence, but it cannot silently approve its own release constraint.

Formally, a candidate enters the release gate only when replay, privacy, and calibrated policy checks all pass:
\begin{equation}
\mathrm{admit}(c)=\mathbf{1}[R_c\land P_c\land \mathrm{EDS}(c)\ge \tau],
\end{equation}
with high-impact or low-confidence cases routed to review regardless of score. This predicate is a policy contract, not a measured result in the current study.

\section{Limitations and Threats to Validity}

\paragraph{One local corpus.}
The data come from one workstation over six weeks and are dominated by CodeAgent. The three source formats demonstrate heterogeneity, but they do not represent the full space of agent runtimes, operating systems, or workloads.

\paragraph{Programmatic labels.}
Injected faults have exact labels, but their transformations overlap with the invariants under test. The experiment validates implementation sensitivity, not ecological prevalence. Production estimates require a frozen, independently annotated sample and repeated end-to-end executions.

\paragraph{Selected controls.}
Controls are chosen because they pass the strict graph checker, so the reported precision and specificity must not be read as production false-positive rates. The natural audit, where 42 of 234 readable traces are flagged, better illustrates the need for source-aware contracts and adjudication.

\paragraph{Unmeasured semantic layer.}
We intentionally do not report an LLM judge score. The semantic corruption result shows the need for such a layer or an effect verifier, but evaluating it requires independent labels, model/version disclosure, calibration, and cost measurement.

\paragraph{Prototype gaps.}
The current desktop evaluator stores its benchmark state in browser local storage and includes a random ``simulate regression'' action for demonstration. Those records are excluded. The offline scripts do not yet promote natural failures into end-to-end runtime tests, and the prototype has not been validated on Windows hardware.

\section{Privacy, Ethics, and Reproducibility}

\paragraph{Generative-tool disclosure.}
Generative AI tools were used to assist with language editing and to prepare the architecture illustration. The authors reviewed and verified the manuscript, source code, figures, references, and reported statistics, and take responsibility for the final content.

Execution traces can contain more sensitive information than final answers: user identities, repository paths, prompts, conversation history, tool parameters, file contents, and credentials returned by a tool. Our analysis never exports payload values. A publishable dataset should be created through an allowlist, with stable pseudonyms for graph linkage, per-task timestamp shifts when wall-clock time is unnecessary, and manual review of any free-text example. Secrets must be removed before hashing because hashes do not make low-entropy secrets safe.

The Rust workspace declares an MIT license in package metadata, but the audited snapshot lacks a root license file. The artifact should not be advertised as an open-source release until that file and a public release location are present. The analysis scripts, aggregate JSON/CSV, BibTeX, and LaTeX source can be released without the raw corpus. The Rust workspace passes all 10 tests in the audited snapshot; the analysis pipeline passes six deterministic unit tests.

\section{Conclusion}

Runtime traces make a class of agent failures visible that terminal scores cannot see, but collecting more log text is not enough. Cross-runtime evaluation depends on explicit source provenance, lifecycle rules, event identity, and call linkage. In our local corpus, these details reveal completed tasks with internal failures and legacy traces with broken pairs. On trace-derived faults, graph-integrity checks substantially improve over outcome and flat-sequence gates, while silent content corruption remains invisible. The practical lesson is restrained: graphs are strong evidence about execution structure, not about meaning. A defensible quality gate layers structural checks with independent effect or semantic verification, preserves uncertainty through abstention, and admits new regression assets only after replay and review.

\footnotesize
\bibliographystyle{plainnat}
\bibliography{references}

\end{document}